\documentclass[10pt,twocolumn,letterpaper]{article}
\usepackage[pagenumbers]{cvpr}

\usepackage{cuted} 

\usepackage{currfile} 

\usepackage{caption} 

\usepackage{microtype}

\usepackage{amsmath,amssymb,booktabs,graphicx,tabularx,needspace}
\definecolor{violet}{HTML}{7561A5}
\definecolor{figureframe}{HTML}{B8C2CC}
\definecolor{cvprblue}{rgb}{0.21,0.49,0.74}
\usepackage[pagebackref,breaklinks,colorlinks,allcolors=cvprblue]{hyperref}

\title{GET-VLA: Grounded Execution Tokens for\\Compact Vision-Language-Action Policies}
\author{Iok Tong Lei \qquad Ying Jie Yap \qquad Zhidong Deng\thanks{Corresponding author.}\\
Department of Computer Science and Technology, Tsinghua University\\
Beijing, China\\
{\tt\small lixt22@mails.tsinghua.edu.cn \qquad michael@mail.tsinghua.edu.cn}\\[3pt]
{\normalsize Project page\enspace\href{https://999tom.github.io/get-vla/}{\texttt{https://999tom.github.io/get-vla/}}}}
\hypersetup{
  pdftitle={GET-VLA: Grounded Execution Tokens for Compact Vision-Language-Action Policies},
  pdfauthor={Iok Tong Lei, Ying Jie Yap, Zhidong Deng},
  pdfsubject={Preprint},
  pdfkeywords={Vision-language-action models, Robot learning, Closed-loop control, Predictive representations}
}
\begin{document}
\raggedbottom
\maketitle
\begin{strip}
\vspace*{-28pt}
\centering
{\setlength{\fboxsep}{10pt}\setlength{\fboxrule}{0.5pt}%
\fcolorbox{figureframe}{white}{\parbox[c]{\dimexpr\textwidth-2\fboxsep-2\fboxrule\relax}{\centering\includegraphics[width=0.90\textwidth]{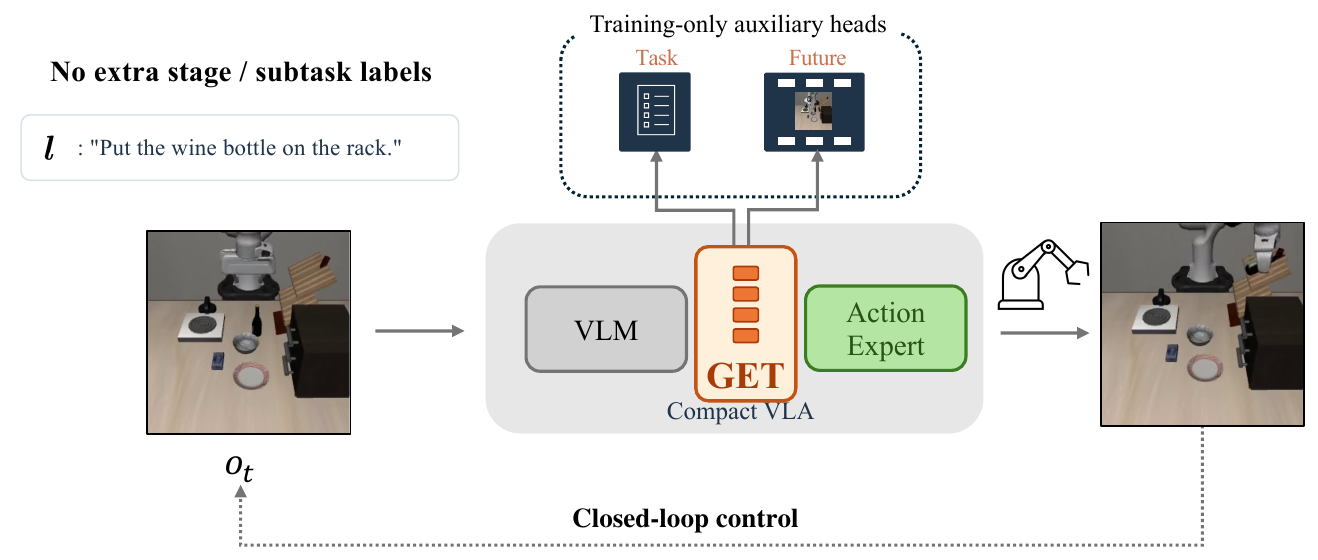}}}}
\captionof{figure}{\textbf{Learning an execution interface for compact control.} Current images and the instruction form GET at each policy query. Task classification and future-feature supervision accompany end-to-end action learning during training. The future-image icon denotes the training target for feature prediction. Direct visual/state pathways are omitted in this conceptual view. Training uses demonstrations and whole-task labels without additional stage or subtask annotations.}
\label{fig:overview}
\end{strip}
\begin{abstract}
A task instruction stays the same while a robot's next action changes with the scene. How should a compact policy learn an action-conditioning representation that retains the task goal and captures information relevant to subsequent observations? We introduce Grounded Execution Tokens (GET), a continuous execution interface jointly shaped by task discrimination and spatial future-feature prediction. Both objectives supervise the same observation-and-instruction-conditioned tokens used for action generation, coupling task information and predictive learning to control through a compact representation. GET updates at each policy query and requires no execution-stage annotations or generated subtask descriptions. The auxiliary prediction heads are used only during training. Built on XS-VLA, GET-VLA achieves 92.75\% mean success across two training seeds on LIBERO, 2.50 percentage points above XS-VLA's reported two-seed mean, with one policy jointly trained on 40 tasks. Component ablations support jointly supervising the action-conditioning interface, while token interventions show that the policy uses GET and benefits from updating it during execution.
\end{abstract}
\section{Introduction}
A robot may follow the same instruction throughout a task, while changes in the scene call for different actions. Language-conditioned manipulation connects task semantics with spatial control~\cite{cliport,peract,vima}, and large demonstration collections broaden the tasks and embodiments available for learning~\cite{bridge,oxe}. RT-1 and RT-2 demonstrate shared robotic control and the transfer of vision-language knowledge~\cite{rt1,rt2}; OpenVLA and Octo make generalist policies available for adaptation~\cite{openvla,octo}. Across action chunking, diffusion policies, and flow-based VLAs, the representation conditioning action generation remains a consequential design choice~\cite{act,diffusionpolicy,pi0}.

This choice is especially relevant for compact policies. SmolVLA and TinyVLA investigate accessible, efficient vision-language control~\cite{smolvla,tinyvla}, while fine-tuning strategies, action-head design, and sparse experts offer complementary improvements~\cite{oft,effvla,smolmoe}. TurboVLA directly fuses visual and language features through a lightweight architecture~\cite{turbovla}. Observation-conditioned policies already update their hidden states at each query. We study how to train the representation that conditions actions: \emph{can task discrimination and future-feature prediction jointly shape a compact interface for closed-loop control?}

There are several ways to connect goals with execution. Language-mediated systems use affordance-guided skill selection, embodied reasoning, or intermediate motion descriptions~\cite{saycan,palme,rth,ecot}; high-level semantic prediction also contributes to generalist VLA training~\cite{pi05}. Latent planning offers continuous alternatives~\cite{thinkact,fastthinkact}. Predictive learning provides another source of supervision: image and video feature prediction can shape representations without pixel reconstruction~\cite{ijepa,vjepa,vjepa2}, and robot policies already exploit future latent targets~\cite{flare,phrvla,vlajepa,jepawam}. These precedents motivate a more specific question: which representation should receive predictive supervision, and how should that representation participate in action generation?

We introduce \emph{Grounded Execution Tokens} (GET; Fig.~\ref{fig:overview}), a compact instruction-to-action interface that is learned to be both task-discriminative and predictive. At each policy query, GET reads the current images and instruction to form continuous execution tokens. The action branch receives these tokens alongside direct visual and robot-state inputs, with its raw text positions masked. This design gives instruction content an observation-conditioned route to control while retaining the direct inputs for detailed spatial and state information. We use execution representation to denote these action-conditioning tokens. Their roles are learned from demonstrations and auxiliary targets, and they are recomputed at each policy query.

Our central design choice is to bring task discrimination and future-feature prediction into \emph{the representation used for action generation}. Whole-task supervision encourages GET to retain the intended task, while regional future-feature supervision trains it to capture information relevant to subsequent observations. Action learning couples both objectives to control through the same tokens. The task label remains constant as the observation and future target change, jointly shaping an interface that preserves task identity while updating its execution context. A frozen visual teacher supplies the regional targets. At deployment, the action branch consumes GET directly and the future predictor is removed. Ablations assess both objectives; control interventions examine how the policy \mbox{uses GET}.

We instantiate GET-VLA on XS-VLA~\cite{xsvla}, treating the inherited controller as an implementation platform. We evaluate closed-loop control in LIBERO's multi-task setting~\cite{libero}, jointly training one policy per run on 40 tasks across four suites. GET-VLA achieves 92.75\% mean success across two independent training seeds, versus the 90.25\% two-seed mean reported for XS-VLA~\cite{xsvla}. We use the SmolVLA (0.24B) variant~\cite{smolvla}, based on SmolVLM2-256M-Video-Instruct~\cite{smolvlm2_256_card} (SmolVLM2-256M for short), and label our partially unfrozen retraining SmolVLA (256M backbone). Further evaluation on SmolVLA supports GET's applicability beyond the XS-VLA implementation (Appendix~\ref{sec:smol_details}). On a physical ALOHA robot, one jointly trained policy succeeds in 20/20 cup placements, 18/20 spoon-and-bowl placements, and 4/20 cube-stacking trials (Appendix~\ref{sec:real_robot}).

Our contributions are:
\begin{itemize}
    \item \textbf{A compact instruction-to-action interface.} GET forms four execution tokens from current images and instructions to condition actions, retaining direct visual and state pathways. This interface provides a shared target for action learning and auxiliary supervision.
    \item \textbf{Task-discriminative and predictive execution representations.} Task classification and regional future-feature prediction shape the same tokens consumed by the action branch. Action gradients connect both objectives to control, and the learned interface is used directly at deployment with the auxiliary predictor removed.
    \item \textbf{Evidence for closed-loop effectiveness and representation use.} We evaluate GET in LIBERO's 40-task joint-training setting. Component comparisons retain the GET architecture while varying auxiliary supervision and its location; checkpoint-level interventions examine dependence on GET and its updates.
\end{itemize}

\section{Related Work}
\paragraph{Compact VLA policies and action conditioning.}
Diffusion Policy generates continuous actions through diffusion, Octo learns a generalist diffusion policy, and OpenVLA adapts a pretrained VLM for action-token prediction~\cite{diffusionpolicy,octo,openvla}. SmolVLA and TinyVLA combine compact multimodal representations with continuous action generation~\cite{smolvla,tinyvla}. OpenVLA-OFT studies adaptation choices affecting speed and success~\cite{oft}, EffVLA examines action-head design and efficiency~\cite{effvla}, and SmolVLA-MoE replaces dense action-expert FFNs with routed and shared experts while freezing the VLM backbone~\cite{smolmoe}. TurboVLA studies efficient control through direct visual-language interaction~\cite{turbovla}. X-VLA uses source-specific soft prompts for cross-embodiment learning~\cite{xvla}, while SpatialVLA introduces spatial encodings and action discretization~\cite{spatialvla}. XS-VLA contributes CSD initialization and demonstration-conditioned latent flow learning~\cite{xsvla}. GET-VLA retains these components and adds an observation-conditioned action interface, jointly supervised by task classification and regional future-feature prediction. GET updates from current images and instructions at deployment; the inherited demonstration latent remains fixed.

\paragraph{Extensions evaluated on SmolVLA.}
SmolVLA~\cite{smolvla} provides a common implementation family, but its extensions intervene at different points. PHR-VLA adds future latent-dynamics supervision~\cite{phrvla}; SmolVLA-MoE expands action-expert capacity through sparse routing~\cite{smolmoe}. SMILE predicts spline coefficients to improve action smoothness and permit longer execution horizons~\cite{smile}. TILDE uses SmolVLA as a student of a larger teacher, adding on-policy supervision and teacher recovery trajectories~\cite{tilde}. A2C2 corrects chunks using fresh observations, while Backtrack attaches failure prediction and a retreat controller to a frozen policy~\cite{a2c2,backtrack}. GET studies the continuous execution-conditioning representation and its task/future supervision. Table~\ref{tab:smolvla_family} separates published results under their source protocols from local comparisons.

\paragraph{Intermediate language and latent execution representations.}
RT-H uses language motions to connect task instructions with actions~\cite{rth}; ECoT supervises embodied reasoning before control~\cite{ecot}. ERVLA uses training-time reasoning dropout to enable direct action inference without decoding reasoning~\cite{ervla}. ThinkAct uses reinforced visual latent planning, and Fast-ThinkAct studies teacher-guided verbalizable latent planning~\cite{thinkact,fastthinkact}. LIT learns a supervised latent interface for an action prior~\cite{lit}. Perceiver introduces a learned latent attention bottleneck~\cite{perceiver}; Flamingo and BLIP-2 use learned interfaces to connect visual features with language models~\cite{flamingo,blip2}. GET builds on these learned-interface designs by jointly shaping an observation-conditioned action interface with overall task identity and regional future targets. Its token roles emerge through action and auxiliary supervision, with the resulting representation updated at each control query. 

\paragraph{Predictive representations for robot control.}
GR-1 and GR-2 connect video prediction and action learning~\cite{gr1,gr2}; DreamVLA predicts dynamic, spatial, and semantic world knowledge~\cite{dreamvla}. FutureVLA learns visuomotor predictive embeddings and transfers them through alignment~\cite{futurevla}. PLaW-VLA and WAVE-0 use predicted latent futures to condition action generation~\cite{plawvla,wave0}. GET applies predictive supervision to the execution interface through a training-only head; the deployed action branch consumes GET directly.

The closest comparisons are feature-prediction approaches. FLARE aligns policy features with future observation embeddings and develops action-aware embedding targets~\cite{flare}. PHR-VLA applies auxiliary planning-horizon supervision and explicitly investigates camera view, spatial granularity, and encoder choice~\cite{phrvla}. GET focuses predictive supervision on a compact, instruction-conditioned interface that directly conditions the action branch. Task classification shapes this same interface. Our experiments compare prediction from GET and pre-language visual features, and assess the contribution of each auxiliary objective.

\paragraph{Joint-embedding prediction and spatial targets.}
I-JEPA predicts target-block representations from image context, and V-JEPA learns video features through predictive objectives~\cite{ijepa,vjepa}. V-JEPA 2 further studies action-conditioned prediction for robot planning~\cite{vjepa2}. VLA-JEPA learns latent actions through prediction in a V-JEPA 2 feature space and combines this objective with flow-based action learning~\cite{vlajepa}. JEPA-WAM couples spatially structured current--future targets and action generation through a shared predictor and also evaluates its objective with $\pi_{0.5}$~\cite{jepawam}. GET uses a frozen copy of its initialized visual encoder to supervise future regional features from the same tokens consumed by the action branch. GET predicts future feature grids; JEPA-WAM jointly constructs current and future targets. We investigate this interface in a compact policy with task classification and retained direct visual/state pathways. Predictive supervision shapes the interface used directly for action generation.

\paragraph{Evidence for representation use.}
Probing studies distinguish properties recoverable from a representation from conclusions that depend on probe controls and capacity~\cite{probecontrols,infoprobe}. For execution tokens, representation content and behavioral use are complementary questions. Our normal, zeroed, and fixed-initial-token comparisons examine different aspects of dependence on GET. Zeroing is a distribution-shifting intervention; fixed-initial GET retains the original interface while testing the value of subsequent updates, with current visual and state inputs still available. We report closed-loop performance separately from any claims about the contents of the representation.

\begin{figure*}[t]
\centering
{\setlength{\fboxsep}{10pt}\setlength{\fboxrule}{0.5pt}%
\fcolorbox{figureframe}{white}{\parbox[c]{\dimexpr\textwidth-2\fboxsep-2\fboxrule\relax}{\centering\includegraphics[width=0.86\textwidth]{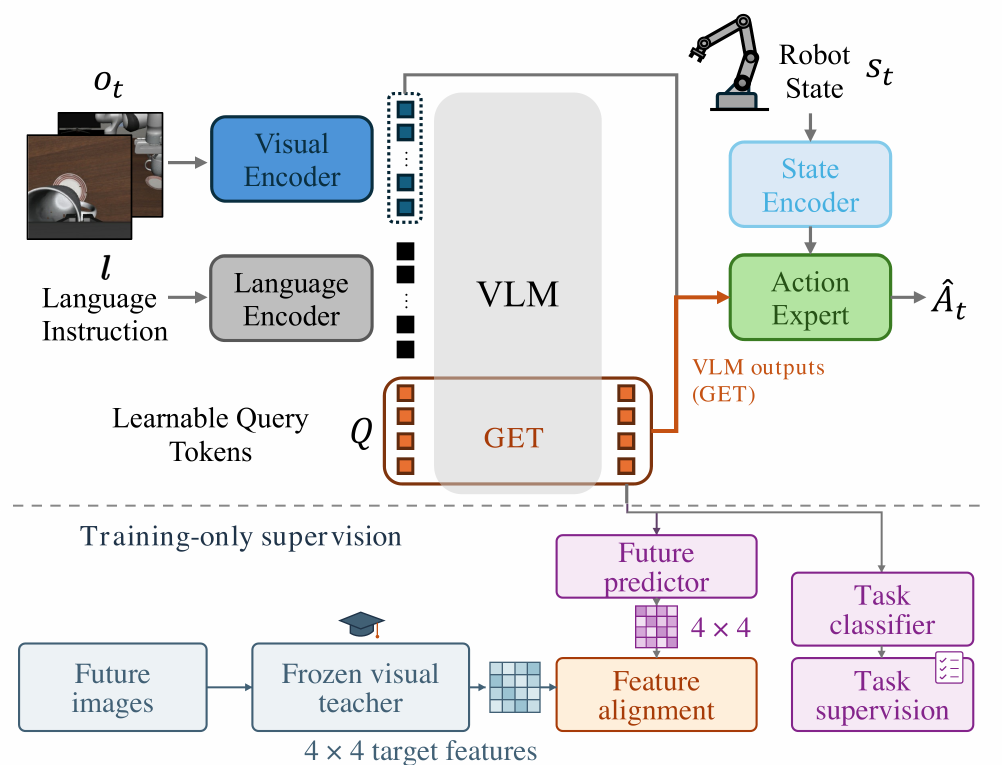}}}}
\caption{\textbf{GET-VLA interface schematic.} Learnable queries read current visual and instruction embeddings; their output hidden states form GET and condition action generation alongside direct vision and state inputs. The action pathway abstracts a second VLM conditioning pass with shared weights. Training-only future prediction aligns predicted grids (purple) with frozen-teacher targets (blue): $4\times4$ features per view at $t+10$, using masked cosine loss and stopped target gradients. Task CE supervises mean-pooled GET. The orange path carries VLM output states (GET) to action conditioning; optimization settings are documented separately. Direct text positions are masked in action conditioning.}
\label{fig:method}
\end{figure*}
\Needspace{7\baselineskip}
\section{Method}
\label{sec:method}

\subsection{Grounded execution interface}
The policy receives current images $I_t$, instruction $\ell$, and state $s_t$; GET is recomputed from images and instruction at each query. We retain the base policy's direct visual and state inputs, and its action expert~\cite{xsvla}; inherited latent-conditioning details are given in Appendix~\ref{sec:base_details}.

Let $V_t$ denote vision-encoder/connector embeddings and $E(\ell)$ the instruction embeddings. Four shared learnable query vectors $Q\in\mathbb R^{4\times d}$ ($d=576$) read this context through the VLM:
\begin{equation}
Z_t=\operatorname{LN}\!\left(F_\theta([V_t,E(\ell),Q])_Q\right),
\quad Z_t\in\mathbb R^{4\times d}.
\label{eq:get}
\end{equation}
The subscript selects query-position outputs. The queries are internal model parameters; their hidden states vary with observations and instructions. All four vectors are computed jointly, with their roles learned through \mbox{joint supervision}.

The semantic attention mask lets queries read image and instruction context and one another. Image and text positions cannot read the queries. Robot state and padding are excluded from this semantic computation. Thus $Z_t$ does not receive task IDs, demonstration actions, future images, or state as inputs.

\subsection{Conditioning the action expert}
The action branch consumes all four GET vectors together with pre-language visual embeddings and robot state. A second conditioning forward pass shares VLM weights with GET formation but starts with a fresh action cache. The semantic cache and language-fused visual outputs are not reused. In the main configuration, raw text embeddings are zeroed and their positions masked, so instruction content reaches the action branch through GET. Direct visual and state inputs may still provide task-identifying cues.

Abstracting the inherited controller as $\pi_{\mathrm{base}}$, action generation is
\begin{equation}
\hat A_t=\pi_{\mathrm{base}}(V_t,s_t,Z_t;\epsilon_t),
\end{equation}
where $\epsilon_t$ denotes action-sampling noise. The action-conditioning pass subsequently fuses GET with robot state. Both passes reuse the same vision-encoder outputs, while their VLM context computations remain separate. Gradients from action learning pass through the complete GET sequence, training the interface for action~generation. 

\subsection{Task-discriminative supervision}
Only the classifier pools GET; the action branch retains the complete sequence:
\begin{equation}
\bar z_t=\tfrac14\sum_{i=1}^{4}z_{t,i},\qquad
\mathcal L_{\mathrm{task}}=-\log\big[\operatorname{softmax}(W\bar z_t+b)\big]_{y}.
\end{equation}
The label $y$ is the overall task ID (40 classes for LIBERO N40). It supplies auxiliary classification supervision that updates GET and the classifier; neither labels nor logits select execution tokens or enter the action branch. This objective encourages task-discriminative information. The task label stays constant along a demonstration, while GET varies with the current observation. Task classification therefore supplies a shared task-level training signal alongside the observation-dependent action and future targets.

\subsection{Spatial future-feature supervision}
A training-only cross-attention predictor maps GET to future visual features (Appendix~\ref{sec:future_details}). For each LIBERO camera $c\in\{1,2\}$, a frozen copy of the initialized visual encoder $T_{\bar\theta}$ encodes the demonstration image ten data frames ahead. Adaptive average pooling provides a $4\times4$ grid:
\begin{equation}
Y_{t,c}=\operatorname{sg}\!\left[\operatorname{Pool}_{4\times4}
\big(T_{\bar\theta}(I_{t+10,c})\big)\right],
\quad \hat Y_{t,c}=g_\psi(Z_t)_c.
\end{equation}
Here $\operatorname{sg}$ stops gradients. The teacher retains its initialized weights in evaluation mode. Future observations supply training targets at an offset of ten dataset frames. The $4\times4$ target resolution is independent of the four GET tokens. For each view, the teacher supplies 768-dimensional patch features from its last layer. We restore their two-dimensional layout before pooling, preserving regional organization in the supervision. The two camera targets retain separate view and region indices throughout prediction and loss computation.

The predictor projects GET to a 256-dimensional memory. Thirty-two learned queries, one per view and target region, read this memory through a single four-head cross-attention layer. Each query receives a learned linear embedding of the normalized offset $\Delta/50$, with $\Delta=10$. A residual connection and MLP produce 768-dimensional regional predictions. Every prediction query attends to all four GET vectors, allowing the compact interface to support a spatially distributed target.

Let $m_{t,c,p}$ indicate a valid future target at region $p$. The future objective compares predicted and target features with a masked cosine distance:
\begin{equation}
\mathcal L_{\mathrm{future}}=
\frac{\sum_{t,c,p}m_{t,c,p}\left(1-
\frac{\langle\hat y_{t,c,p},y_{t,c,p}\rangle}
{\|\hat y_{t,c,p}\|_2\|y_{t,c,p}\|_2}\right)}
{\max(1,\sum_{t,c,p}m_{t,c,p})}.
\label{eq:future}
\end{equation}
The mask excludes episode-end padding from supervision. Equation~\eqref{eq:future} expresses the valid-target average; target resolution and GET token count are separate design choices.

\subsection{Joint optimization and deployment}
The complete objective is
\begin{equation}
\mathcal L=\mathcal L_{\mathrm{base}}
+0.1\mathcal L_{\mathrm{task}}
+0.05\mathcal L_{\mathrm{future}}.
\label{eq:total}
\end{equation}
$\mathcal L_{\mathrm{base}}$ retains the inherited action-training objective (Appendix~\ref{sec:base_details}). Action, task, and future gradients update GET and its formation pathway; the teacher weights \mbox{stay fixed}. 

Inference uses current observations, instruction, and state. The future predictor and teacher are removed; the stored classifier does not condition actions. GET is recomputed at each query. Its semantic forward pass and conditioning tokens remain part of inference computation. Each query generates a 50-action chunk; evaluation executes its first ten actions before acquiring a new observation and recomputing GET. The instruction remains available at every query, allowing the execution representation to change with the scene.

\begin{table*}[t]
\centering\small\setlength{\tabcolsep}{3pt}
\begin{tabular}{lcrrrrr}
\toprule
Policy & Params (B) & Spatial & Object & Goal & Long & Avg.\\
\midrule
\multicolumn{7}{l}{\textit{Published results --- each source's original training and evaluation protocol}}\\
SmolVLA (0.24B)~\cite{smolvla} & 0.24 & 87.00 & 93.00 & 88.00 & 63.00 & 82.75\\
SmolVLA (0.45B)~\cite{smolvla} & 0.45 & 90.00 & 96.00 & 92.00 & 71.00 & 87.30\\
SmolVLA-MoE~\cite{smolmoe} & 0.80 / 0.50$^{a}$ & 87.00 & 93.00 & 93.00 & 65.00 & 84.25$^{b}$\\
PHR-VLA~\cite{phrvla} & 0.45 & 88.70 & 98.00 & 92.40 & 74.40 & 88.40\\
SMILE-SmolVLA~\cite{smile} & 0.40 & 84.80 & 95.00 & 86.80 & 63.60 & 82.60\\
TILDE (SmolVLA)~\cite{tilde} & -- & 88.00 & 96.60 & 94.00 & 79.60 & 89.60\\
SmolVLA+Backtrack~\cite{backtrack} & 0.454$^{c}$ & 89.76 & 94.52 & 93.96 & 68.40 & 86.66$^{c}$\\
XS-VLA~\cite{xsvla} & 0.244 & 93.00 & 92.00 & 86.50 & 89.50 & 90.25\\
\midrule
\multicolumn{7}{l}{\textit{Local results --- original protocol; 100 rollouts per suite per seed}}\\
\textbf{GET-VLA} & 0.24485$^{d}$ & 96.00 & 94.50 & 90.50 & 90.00 & \textbf{92.75}\\
\bottomrule
\end{tabular}
\caption{\textbf{LIBERO success (\%).} Published results retain source-specific protocols; local results use the shared evaluation implementation. GET reports two training seeds with 100 rollouts per suite per seed (Appendix~\ref{sec:seed_results}). Budgets are documented in the settings and appendix. $^a$Stored/active parameters. $^b$Reported MoE average differs from its suite mean. $^{c,d}$Derived scores and parameter conventions are detailed in Appendix~\ref{sec:smolvla_protocols}. Published SmolVLA rows follow its original paper~\cite{smolvla}. Dashes indicate values not reported here.}
\label{tab:main}
\label{tab:smolvla_family}
\end{table*}

\section{Experimental Design}
\subsection{Benchmarks and primary comparisons}
\paragraph{LIBERO.}
We evaluate closed-loop control under a multi-task setting: a single policy per run is jointly trained on all 40 LIBERO tasks in Spatial, Object, Goal, and Long~\cite{libero}. Our local runs and ablations report 80K checkpoints, chosen for training-time feasibility after preliminary runs. The main GET run uses all 1,693 demonstrations (273,465 frames) in the 40-task \texttt{HuggingFaceVLA/libero} version. GET uses two independent training seeds. All ablations use seed 1000; no recovery data are used.

\paragraph{Perturbation robustness on a LIBERO-Plus subset.}
Our reported LIBERO-Plus subset~\cite{liberoplus} contains one variant per retained category for each of 40 base tasks: six categories and 240 variants. Policies trained on original LIBERO are evaluated without LIBERO-Plus fine-tuning. It covers background, camera, language, lighting, object layout, and robot initialization. It tests robustness of existing tasks under distribution shifts. Selection and evaluation details are in Appendix~\ref{sec:plus_protocol}.

\subsection{Implementation details}
Local XS-VLA and GET-VLA runs use weights obtained with XS-VLA's CSD method~\cite{xsvla}. These local runs and the ablations share data, preprocessing, common-module initialization, and optimization settings. Component comparisons retain these shared settings. We use AdamW, effective batch size 32, and peak learning rate $10^{-4}$ after 1K warm-up updates. Cosine decay reaches $2.5\times10^{-6}$ at 30K and remains constant thereafter. We report 80K checkpoints; the main GET run was configured for 160K. Additional experimental details and analyses are provided in the appendices. For LIBERO, we train GET-VLA mainly on two RTX 3090 GPUs and evaluate on one, excluding pretraining and CSD. GET-VLA has 244.85M deployment, 331.97M training-total, and 217.15M trainable parameters (Appendix~\ref{sec:smolvla_protocols}).

\subsection{Comparison scope and evaluation}
For the local XS-VLA run and both GET-VLA training seeds, each policy query executes ten actions and uses ten flow-denoising steps. They share the original LeRobot-based initialization procedure~\cite{lerobot} and episode limits, but the reset order in this implementation does not guarantee paired official initial states (Appendix~\ref{sec:comparison_details}). Each run uses 100 rollouts per suite, with equal suite weights. The seed-1000 GET checkpoint supplies the component reference and the normal reference for token interventions. Intervention effects are measured as differences in aggregate success rates.

Published results retain their original protocols and are separated from local measurements. Training updates and computational cost are distinct quantities. We assess the complete GET design; its additional semantic forward pass remains part of inference.

\begin{table*}[t]
\centering\small\setlength{\tabcolsep}{3pt}
\begin{tabular}{lcccrrrrr}
\toprule
Configuration & Task CE & Future weight & Grid & Spatial & Object & Goal & Long & Avg.\\
\midrule
\textbf{Full GET (seed 1000)} & 0.1 & 0.05 & $4\times4$ & 96 & 96 & 93 & 89 & \textbf{93.50}\\
Full GET without task CE & 0 & 0.05 & $4\times4$ & 90 & 91 & 46 & 81 & 77.00\\
Without future loss & 0.1 & 0 & -- & 94 & 94 & 80 & 81 & 87.25\\
GET without auxiliary losses$^a$ & 0 & 0 & -- & 82 & 86 & 72 & 84 & 81.00\\
Lower-resolution future & 0.1 & 0.05 & $2\times2$ & 92 & 91 & 87 & 80 & 87.50\\
Future on visual features & 0.1 & 0.05 & $4\times4$ & 85 & 92 & 85 & 81 & 85.75\\
\bottomrule
\end{tabular}
\caption{\textbf{Component comparisons.} Success rates are percentages. Each variant uses 100 rollouts per suite. $^a$For joint auxiliary-loss removal, we use the first ten rollouts per task from its original evaluation logs; Table~\ref{tab:noaux_subset} in the appendix reports both the standardized and full counts. The full-method row is also the GET-targeted reference for the visual-feature comparison. All variants use training seed 1000; the 93.50\% reference is a single-checkpoint result, distinct from the main-table two-seed mean.}
\label{tab:ablation}
\end{table*}

\section{Results and Component Analysis}
\subsection{Closed-loop control on LIBERO}
\label{sec:libero_results}
Table~\ref{tab:main} compares GET-VLA's 92.75\% two-seed mean with XS-VLA's reported 90.25\% two-seed mean~\cite{xsvla}, a difference of 2.50 percentage points. Published results retain their source-specific training and evaluation protocols. GET per-seed results appear in Appendix~\ref{sec:seed_results}. Component and control comparisons use training seed 1000 as the reference.

\paragraph{Where GET helps.}
The largest difference from the reported XS-VLA results occurs on LIBERO-Goal, where tasks share objects and spatial relationships but differ in their goals~\cite{libero}. GET achieves 90.50\% mean success, compared with the reported 86.50\% for XS-VLA. This pattern is consistent with conditioning actions on a representation that combines the instruction with the current observation. Lower Goal success without task classification (46\%) or future supervision (80\%) further supports their contribution within the complete design (Table~\ref{tab:ablation}). Relative to reported XS-VLA scores, GET is also higher by 3.00 points on Spatial, 2.50 on Object, and 0.50 on Long.

\begin{figure*}[t]
\centering
{\setlength{\fboxsep}{10pt}\setlength{\fboxrule}{0.5pt}%
\fcolorbox{figureframe}{white}{\parbox[c]{\dimexpr\textwidth-2\fboxsep-2\fboxrule\relax}{\centering\includegraphics[width=0.94\textwidth]{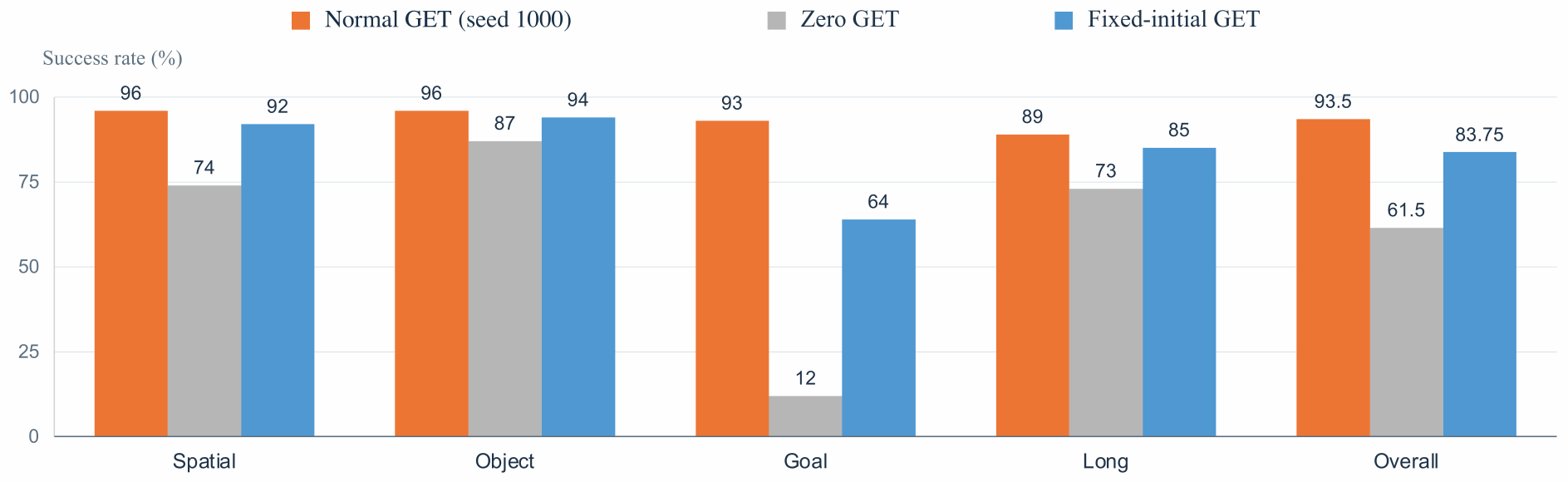}}}}
\caption{\textbf{Control interventions on the same $4\times4$ seed-1000 checkpoint.} The seed-1000 normal evaluation (93.50\%) is shared by both comparisons; zero and fixed-initial GET score 61.50\% and 83.75\%. Each setting uses 100 rollouts per suite. These aggregate differences assess dependence on GET and its updates; zeroing also introduces a distribution shift.}
\label{fig:control}
\end{figure*}

\subsection{Component contributions}
Table~\ref{tab:ablation} compares individual and joint auxiliary-loss removal, target resolution, and the representation receiving future supervision. The no-CE variant retains future supervision and GET; the no-future variant retains task CE. The resolution comparison changes the target grid and predictor output size while retaining \mbox{four GET tokens}.

With both auxiliary weights set to zero, the retained GET architecture achieves 324/400 successes (81.00\%) using the base-policy objective alone. Task CE alone yields 87.25\%, while future supervision alone yields 77.00\%, with Goal at 46\%. Combining both objectives yields 93.50\%. Future supervision thus improves the task-supervised configuration, while its standalone result is lower than the base-objective-only variant. These results support the joint training design and show configuration-dependent benefits of predictive supervision. Reducing the future grid to $2\times2$ yields 87.50\%. 

Applying future supervision to GET achieves 374/400 successes (93.50\%), compared with 343/400 (85.75\%) when it is applied to ordinary visual features: a 7.75-point improvement. The per-suite gains are +11/+4/+8/+8 points. This favors the GET-targeted design among these two variants. The variants differ in both supervision location and representation content: GET is instruction-conditioned, while the visual predictor uses pre-language~embeddings.

\begin{table*}[t]
\centering\small\setlength{\tabcolsep}{4pt}
\begin{tabular}{lrrrrrrrr}
\toprule
Method & Background & Language & Lighting & Layout & Robot init. & Macro & Success/total & Pooled\\
\midrule
XS-VLA & 54.00 & 64.00 & 61.75 & \textbf{77.50} & \textbf{52.50} & 61.95 & 960/1640 & 58.54\\
GET-VLA & \textbf{60.50} & \textbf{73.00} & \textbf{72.50} & 60.00 & 52.25 & \textbf{63.65} & 1057/1640 & \textbf{64.45}\\
\bottomrule
\end{tabular}
\caption{\textbf{LIBERO-Plus perturbations excluding camera viewpoint: post-hoc analysis.} Rates are percentages, from one evaluation round of 80K checkpoints. The five-category subset contains 200 variants and 1,640 rollouts per model. Macro weights categories equally; Pooled weights rollouts. Layout has 40 rollouts; each other category has 400. The full six-category results, including the camera weakness, appear in Appendix~\ref{sec:plus_protocol}. }
\label{tab:plus}
\end{table*}

\begin{figure*}[t]
\centering
{\setlength{\fboxsep}{3pt}\setlength{\fboxrule}{0.5pt}%
\fcolorbox{figureframe}{white}{\parbox[c]{\dimexpr\textwidth-2\fboxsep-2\fboxrule\relax}{\centering\includegraphics[width=0.60\textwidth]{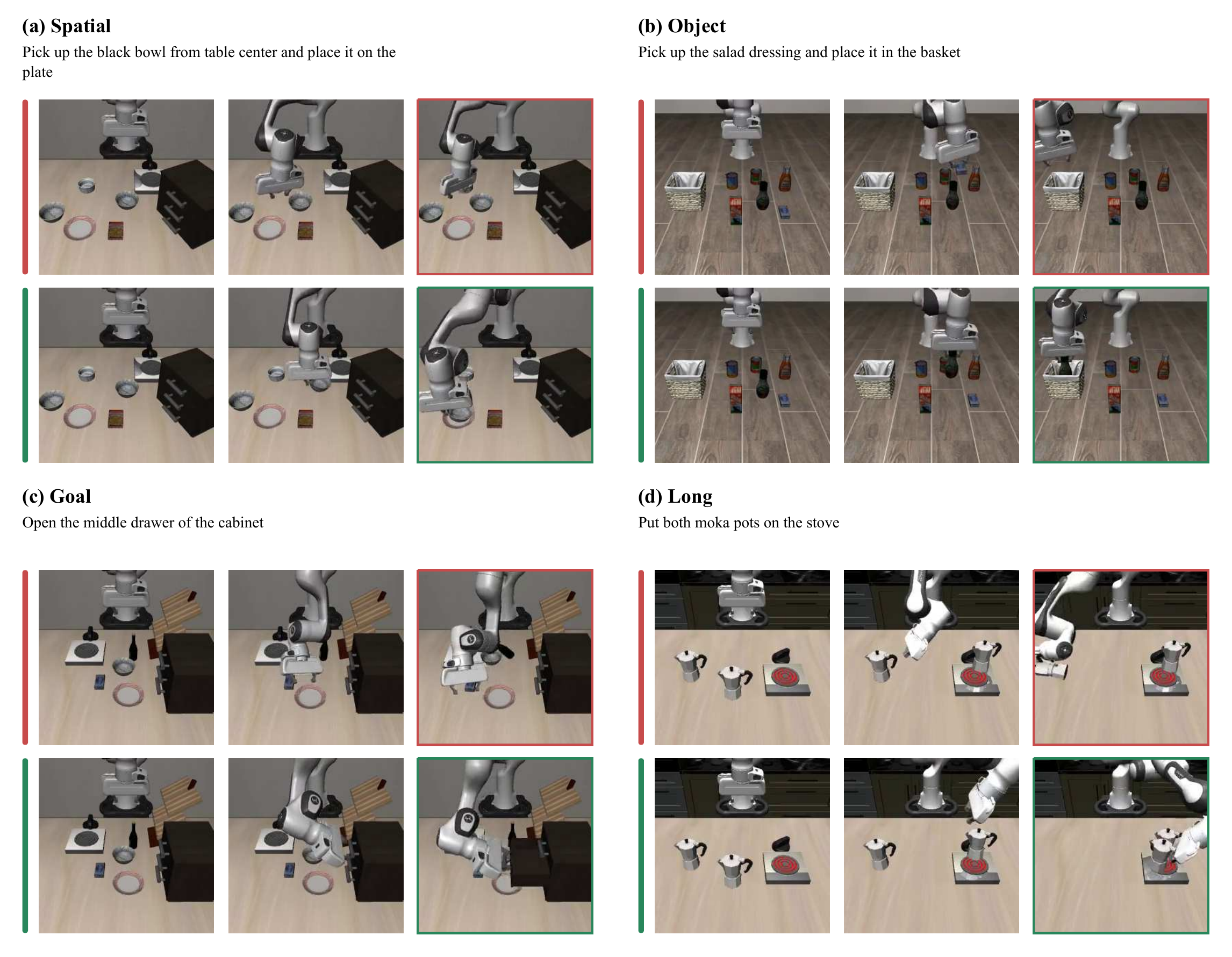}}}}
\caption{\textbf{Execution comparisons across four LIBERO suites.} Red: XS-VLA failure; green: complete GET-VLA success. Columns show 0/60/100\% of each video's own duration. The compared runs share initial image, state, and instruction inputs; action noise is not paired throughout. The examples show selected contrasting outcomes of the complete policies.}
\label{fig:trajectories}
\end{figure*}

\subsection{Control role of GET}
Both interventions use the complete seed-1000 checkpoint and its normal reference of 374/400 (93.50\%; Appendix~\ref{sec:seed_results}). We intervene on normalized GET before action conditioning, retaining the current visual and state inputs. Zeroing removes this conditioning signal and induces a distribution shift. Fixing the initial representation caches GET at the first policy query of each rollout and reuses it until reset, while images and state continue to update. This tests the contribution of subsequent GET~updates.

Relative to the shared normal reference, the observed success difference for zeroing is 32 percentage points. This supports dependence on GET under a distribution-shifting intervention. The fixed-initial run scores 9.75 points below the normal reference. The Goal suite shows the largest observed difference, from 93 to 64 successes. This difference supports updating GET throughout~execution.

\subsection{Perturbation robustness on a LIBERO-Plus subset}
GET improves success by 6.50, 9.00, and 10.75 percentage points under background, language, and lighting perturbations, respectively (Table~\ref{tab:plus}). These gains extend beyond the original LIBERO conditions. In a post-hoc analysis excluding camera viewpoint, five-category macro success rises from 61.95\% to 63.65\%. Gains are perturbation-dependent: layout performance falls, and the full six-category macro drops from 60.38\% to 57.29\% with a pronounced camera weakness (Appendix~\ref{sec:plus_protocol}). Both models use matched tasks, initial states, and evaluation settings. Computational time limits prompted category-wide exclusion of Sensor Noise after partial evaluation. These results cover one evaluation~round.

\subsection{Qualitative execution comparison}
Figure~\ref{fig:trajectories} shows selected XS-VLA failure / GET-VLA success pairs across all four suites. These illustrate contrasting execution outcomes. Six additional pairs appear in Appendix~\ref{sec:additional_cases}. The separate no-future ablation (87.25\% versus 93.50\%) supports future supervision; the trajectory pairs compare complete policies.

\section{Limitations and Conclusion}
GET-VLA learns a task-discriminative, predictive execution interface used directly for action generation, achieving 92.75\% mean LIBERO success across two training seeds. Component comparisons support joint supervision of the interface; interventions support its use and updating, with zeroing subject to distribution shift. Camera-viewpoint changes remain a marked weakness. One hypothesis is that future-feature supervision favors training-view geometry. Future work will investigate viewpoint augmentation and cross-view feature consistency. 

\section*{LLM Usage Statement}
OpenAI Codex assisted with drafting and revising text throughout the manuscript, organizing related work, preparing figures, and checking configuration and result consistency. The authors are responsible for the manuscript, results, and~citations.

\clearpage
{\small\bibliographystyle{ieeenat_fullname}\bibliography{references}}

\clearpage
\appendix
\backrefsetup{disable}
\small
\setlength{\textfloatsep}{8pt plus 2pt minus 2pt}
\setlength{\intextsep}{8pt plus 2pt minus 2pt}
\setlength{\floatsep}{8pt plus 2pt minus 2pt}
\section{Additional Published LIBERO Comparisons}
\label{sec:additional_comparisons}
Table~\ref{tab:additional_published} lists published LIBERO results for additional policies. Each study uses its own evaluation protocol. We use the local XS-VLA comparison and component ablations to measure the contribution of GET under shared settings.

\begin{table}[h]
\centering\small\setlength{\tabcolsep}{2pt}
\begin{tabular}{lccccc}
\toprule
Method & Spa. & Obj. & Goal & Long & Avg.\\
\midrule
Diffusion Policy~\cite{diffusionpolicy} & 78.3 & 92.5 & 68.3 & 50.5 & 72.4\\
Octo~\cite{octo} & 78.9 & 85.7 & 84.6 & 51.1 & 75.1\\
OpenVLA~\cite{openvla} & 84.7 & 88.4 & 79.2 & 53.7 & 76.5\\
TurboVLA~\cite{turbovla} & 97.0 & 100.0 & 98.2 & 95.2 & 97.6\\
JEPA-WAM~\cite{jepawam} & 95.6 & 99.4 & 97.2 & 94.6 & 96.7\\
VLA-JEPA~\cite{vlajepa} & 96.2 & 99.6 & 97.2 & 95.8 & 97.2\\
$\pi_{0.5}$+JEPA Obj.~\cite{jepawam} & 99.0 & 98.0 & 97.6 & 96.4 & 97.8\\
\bottomrule
\end{tabular}
\caption{Published success rates (\%) on the four standard LIBERO suites. The Diffusion Policy and Octo scores come from Table~12 of OpenVLA~\cite{openvla}, which reports a separate policy for each suite. We use the TurboVLA v3 results (97.6\% overall). VLA-JEPA uses 50 episodes per task.}
\label{tab:additional_published}
\end{table}

\subsection{Protocol and parameter conventions}
\label{sec:smolvla_protocols}
The published evaluations differ in the number of rollouts, the number of actions executed per query, and the episode length limits. SmolVLA-MoE reports 84.25\% overall. Its four suite scores average 84.50\%, and our table uses the authors' reported overall score. We use SmolVLA (0.24B) for the small policy, following Table~2 of the SmolVLA paper~\cite{smolvla}. Its backbone is SmolVLM2-256M. XS-VLA~\cite{xsvla} labels its locally trained baseline on this backbone SmolVLA-0.25B base. Our local runs use partial VLM unfreezing and are labeled SmolVLA (256M backbone) in Appendix~\ref{sec:smol_details}. Parameter counts follow each paper's convention, including the distinction between stored and active parameters for MoE policies. XS-VLA reports 243.99M parameters at deployment. Our local XS-VLA model has 244.827M parameters in total.

For SmolVLA+Backtrack~\cite{backtrack}, the reported 450.0M policy parameters and 3.97M prediction-head parameters sum to approximately 0.454B. We add the improvement reported in their Table~4 to the control score for each suite. This gives 89.76\% on Spatial, 94.52\% on Object, 93.96\% on Goal, and 68.40\% on Long, averaging 86.66\%. The authors evaluate five seeds with 50 episodes per task, denoise for two steps per query, execute ten actions, and double each suite's episode limit to allow time for recovery.

GET-VLA has 331,970,856 parameters during training, of which 217,152,552 are trainable. Its deployment checkpoint stores 244,853,416 parameters (about 245M). For SmolVLA+GET, the corresponding counts are 331,111,304, 216,293,000, and 243,993,864. All counts exclude buffers and optimizer state. We remove the frozen teacher (86,433,024 parameters) and the future predictor (684,416) at deployment. The checkpoint retains the task classifier (23,080) and VAE posterior (823,872), which the policy skips when generating actions. The GET queries and LayerNorm (3,456) remain active. Both policies train only part of the VLM. The backbone and released SmolVLA model names follow the official model cards~\cite{smolvlm2_256_card,smolvla_base_card,smolvla}.

\section{Comparison Settings and Selection}
\label{sec:comparison_details}
Table~\ref{tab:main} uses the published XS-VLA two-seed mean of 90.25\%. We also compare GET-VLA with a local XS-VLA run under the shared settings in Table~\ref{tab:comparison_settings}.

\begin{table}[h]
\centering\scriptsize\setlength{\tabcolsep}{3pt}
\begin{tabularx}{\columnwidth}{lX}
\toprule
Item & GET-VLA and component comparisons\\
\midrule
Training task set & All 40 LIBERO tasks, jointly trained\\
Reported checkpoints & 80K updates (160K configured for GET seed 1000)\\
Training runs & Two training seeds for GET, seed 1000 for ablations\\
Initialization & Shared base weights after XS-VLA CSD\\
Training data & Same 1,693 demonstrations, 273,465 frames, and preprocessing\\
Effective batch size & 32 for all comparison runs\\
Optimizer and schedule & Shared AdamW settings and learning-rate schedule below\\
Trainable modules & Same unfreezing settings for shared modules, plus GET parameters in the GET variants\\
Action execution & Ten denoising steps and ten executed actions per query\\
Episode setup & Shared reset procedure with possible differences in starting states. Step limits: 280/280/300/520 (Appendix~\ref{sec:original_eval})\\
Rollouts per suite & 100 for standard runs. Both losses removed: 100 in the main comparison, 200 in the original run (Table~\ref{tab:noaux_subset})\\
Component comparisons & 80K checkpoints from seed 1000 with shared training settings\\
\bottomrule
\end{tabularx}
\caption{Training and evaluation settings for the local GET-VLA comparisons.}
\label{tab:comparison_settings}
\end{table}

\subsection{Per-seed GET results}
\label{sec:seed_results}
We evaluate the 80K checkpoints from training seeds 1000 and 1002 over 100 rollouts per suite, for a total of 400 per checkpoint (Table~\ref{tab:get_seeds}). The component ablations use seed 1000, and the control interventions use its GET-VLA checkpoint.
\begin{table}[ht]
\centering\scriptsize\setlength{\tabcolsep}{3pt}
\begin{tabular}{lrrrrr}
\toprule
GET run & Spatial & Object & Goal & Long & Overall\\
\midrule
Seed 1000 & 96/100 & 96/100 & 93/100 & 89/100 & 374/400\\
Seed 1002 & 96/100 & 93/100 & 88/100 & 91/100 & 368/400\\
\midrule
Mean (\%) & 96.00 & 94.50 & 90.50 & 90.00 & 92.75\\
\bottomrule
\end{tabular}
\caption{GET-VLA successes by training seed. Overall success is 93.50\% for seed 1000 and 92.00\% for seed 1002.}
\label{tab:get_seeds}
\end{table}

\subsection{Local XS-VLA comparison}
\label{sec:local_xs_comparison}
For the local comparison, we train XS-VLA and GET-VLA on the same data with seed 1000, with the same preprocessing and optimizer settings. Shared modules use the same CSD initialization and unfreezing settings. We evaluate both 80K checkpoints with ten rollouts per task, ten denoising steps per query, and ten executed actions per query (Table~\ref{tab:local_xs_comparison}).

\begin{table}[ht]
\centering\scriptsize\setlength{\tabcolsep}{3pt}
\begin{tabular}{lrrrrr}
\toprule
Local policy & Spatial & Object & Goal & Long & Overall\\
\midrule
XS-VLA & 94/100 & 96/100 & 81/100 & 87/100 & 358/400\\
GET-VLA & 96/100 & 96/100 & 93/100 & 89/100 & 374/400\\
\midrule
$\Delta$ (pp) & +2.00 & 0.00 & +12.00 & +2.00 & +4.00\\
\bottomrule
\end{tabular}
\caption{Local XS-VLA and GET-VLA success under matched settings (89.50\% and 93.50\%, respectively). Each row represents one training run and one evaluation. The GET-VLA row is the seed-1000 run in Table~\ref{tab:get_seeds}.}
\label{tab:local_xs_comparison}
\end{table}

GET-VLA recorded 16 more successes than the local XS-VLA baseline, a difference of 4.00 percentage points. The largest difference was on Goal, where GET-VLA succeeded in 93 of 100 trials and XS-VLA in 81. The two policies could encounter different initial states and action noise in individual episodes (Appendix~\ref{sec:original_eval}). The 2.50-point difference in the main table compares the two-seed means across studies.

\paragraph{Training configuration.}
We train the main GET model (seed 1000) with AdamW, an effective batch size of 32, $\beta=(0.9,0.95)$, $\epsilon=10^{-8}$, and weight decay $10^{-10}$. The learning rate reaches $10^{-4}$ after 1,000 warm-up updates, decays to $2.5\times10^{-6}$ at update 30,000 on a cosine schedule, and stays there for the rest of training. We clip gradients to a global norm of 10.0. The model uses four GET tokens, a task CE weight of 0.1, and a future-loss weight of 0.05 for predicting a $4\times4$ grid per view ten frames ahead. We evaluate the 80K checkpoint of a run configured for 160K updates. The local XS-VLA run, the second GET seed, and the component ablations share the data, preprocessing, optimizer settings, and initialization of common modules.

\paragraph{Training demonstrations.}
We use all 1,693 demonstrations (273,465 frames) in the 40-task version of \texttt{HuggingFaceVLA/libero}. Individual tasks have between 29 and 50 demonstrations. Table~\ref{tab:demo_counts} gives the breakdown by suite.
\begin{table}[ht]
\centering\small\setlength{\tabcolsep}{4pt}
\begin{tabular}{lrrr}
\toprule
Suite & Tasks & Demonstrations & Per-task range\\
\midrule
Spatial & 10 & 432 & 35--47\\
Object & 10 & 454 & 42--50\\
Goal & 10 & 428 & 33--50\\
Long (LIBERO-10) & 10 & 379 & 29--49\\
\midrule
Total & 40 & 1,693 & 29--50\\
\bottomrule
\end{tabular}
\caption{Demonstration counts in the main GET training dataset.}
\label{tab:demo_counts}
\end{table}

\paragraph{Original LIBERO evaluation procedure.}
\label{sec:original_eval}
For the standard 400-rollout evaluation, we use base seed 1000 and four parallel environments. For each task, we run three batches with environment seeds 1000--1011 and count the first ten rollouts. The four environment slots use official initial-state indices 0--3. Each environment sets its seed and loads its assigned state with \texttt{set\_init\_state}. A subsequent \texttt{reset()} can overwrite that state. Episodes can therefore repeat starting states within a task, and two policies can start the same episode from different states. After reset, each environment takes ten no-op steps. The policy then has up to 280 actions on Spatial and Object, 300 on Goal, and 520 on Long. For LIBERO-Plus we reset the environment before loading the official state (Appendix~\ref{sec:plus_protocol}).

\paragraph{Checkpoint and evaluation selection.}
The 93.50\% reference for seed 1000 comes from the first complete standard evaluation of its 80K checkpoint. The component ablations also use 80K checkpoints. The token interventions use this seed-1000 GET checkpoint. Each intervention compares aggregate success rates because the evaluation does not match the action noise at every decision.

\paragraph{Rollout counts for the no-auxiliary variant.}
With both auxiliary weights set to zero, the model retains the four GET tokens and trains with the base-policy objective alone. The original evaluation ran 20 rollouts per task, yielding 652/800 successes (81.50\%). For the comparison in Table~\ref{tab:ablation}, we count the first ten rollouts per task in their original order, yielding 324/400 (81.00\%). Table~\ref{tab:noaux_subset} reports both counts. Both columns use the same runs, with the same reset and control settings.

\begin{table}[ht]
\centering\small\setlength{\tabcolsep}{3pt}
\begin{tabular}{lrr}
\toprule
Suite & Original 20/task & First 10/task\\
\midrule
Spatial & 164/200 (82.00\%) & 82/100 (82.00\%)\\
Object & 176/200 (88.00\%) & 86/100 (86.00\%)\\
Goal & 145/200 (72.50\%) & 72/100 (72.00\%)\\
Long & 167/200 (83.50\%) & 84/100 (84.00\%)\\
\midrule
Overall & 652/800 (81.50\%) & 324/400 (81.00\%)\\
\bottomrule
\end{tabular}
\caption{GET-VLA trained without task CE or future supervision. The right column uses the first ten trials per task from the run in the left column.}
\label{tab:noaux_subset}
\end{table}

With ten rollouts per task, the model trained without either auxiliary loss scores 81.00\%, 0.50 points below the full 800-rollout result. The complete seed-1000 model scores 93.50\% under the ten-rollout protocol, a difference of 12.50 points.

\section{Implementation Details of Future Supervision}
\label{sec:future_details}
For the two-camera LIBERO setup in Section~3.4, the future predictor reads the same four GET vectors that condition the action branch. Given $Z_t\in\mathbb R^{B\times4\times576}$ for a batch of $B$ samples, it applies layer normalization and projects each vector to 256 dimensions to form the memory $M$. The predictor has 32 learned queries, one per target region (16 per camera). To specify the prediction horizon, we add a learned linear projection of $\Delta/50$ to each query, with $\Delta=10$ frames in the main configuration. A single cross-attention layer with four heads and hidden size 256 lets each query attend to all four GET vectors. The predictor adds the attention output to the query and passes the sum through an MLP.
\begin{align}
M &= \operatorname{Linear}_{576\to256}(\operatorname{LN}(Z_t)),\\
Q_\Delta &= Q_{\mathrm{pred}}+\operatorname{Linear}_{1\to256}(\Delta/50),\\
H &= Q_\Delta+\operatorname{MHA}(Q_\Delta,M,M),\\
\hat F_{t+\Delta} &= \operatorname{reshape}(\operatorname{MLP}(H)).
\end{align}
The MLP applies LayerNorm(256), Linear(256,256), GELU, and Linear(256,768) in sequence. Reshaping its output gives one 768-dimensional prediction per region, with shape $B\times2\times16\times768$. The 32 prediction queries are used only during training. The policy uses its four GET queries during both training and deployment.

We initialize the visual teacher with a copy of the shared visual encoder and keep it frozen in evaluation mode. For each future image, we arrange the final layer's 768-dimensional patch features in their original spatial grid and apply adaptive average pooling to obtain a $4\times4$ target. We stack the two views to obtain a tensor of shape $B\times2\times16\times768$. With gradients stopped at the teacher targets, we average cosine distance across samples, views, and regions, excluding padded frames that fall beyond the end of an episode. We weight this loss by 0.05 and discard the teacher and predictor at deployment.
\section{Implementation Details of the Base Controller}
\label{sec:base_details}
GET-VLA uses the flow-matching action expert and latent conditioning from XS-VLA~\cite{xsvla} (Sections~3.2 and~3.5). During training, the posterior encoder takes the robot state and demonstrated actions and produces a 32-dimensional latent. At inference, we set the latent to zero before projecting it into the action branch. The projected embedding can still be nonzero. The base policy uses the training objective
\begin{equation}
\mathcal L_{\mathrm{base}}=\mathcal L_{\mathrm{flow}}^{\mathrm{Huber}}+\beta(k)\mathcal L_{\mathrm{KL}}.
\end{equation}
The GET encoder reads the current images and instruction. Demonstrated actions and the posterior latent are inputs to the base-policy training path. On LIBERO, the policy takes two $256\times256$ RGB views and an eight-dimensional robot state padded to 32 dimensions. It predicts chunks of 50 seven-dimensional actions. The GET encoder and action-conditioning pass share VLM weights, and the action branch also receives the visual embeddings and robot state directly.

\section{SmolVLA Interface Adaptation}
\label{sec:smol_details}
\begin{table}[ht]
\centering\scriptsize\setlength{\tabcolsep}{3pt}
\begin{tabular}{lrrrrr}
\toprule
Local policy & Spatial & Object & Goal & Long & Avg.\\
\midrule
\shortstack[l]{SmolVLA\\(256M backbone)} & \textbf{92} & 89 & \textbf{83} & 81 & 86.25\\
\quad + GET + CE & \textbf{92} & 94 & 82 & 83 & 87.75\\
\quad + full GET & \textbf{92} & \textbf{95} & 76 & \textbf{91} & \textbf{88.50}\\
\bottomrule
\end{tabular}
\caption{\textbf{LIBERO success rates (\%) for the SmolVLA adaptation.} We evaluate each 80K checkpoint on 100 rollouts per suite (400 total). GET + CE uses task classification as its only auxiliary objective throughout training. Full GET also predicts future features. Bold marks the highest score in each column.}
\label{tab:smol_transfer}
\end{table}

\paragraph{Training and evaluation.}
We initialize the VLM in all three policies with the official SmolVLM2-256M-Video-Instruct weights~\cite{smolvlm2_256_card}. The published SmolVLA setup freezes the VLM. In our experiments, all three policies train the vision encoder and state projection while keeping the last several VLM text layers, final text normalization, and language output head frozen. We match the training data, optimizer settings, and evaluation protocol across variants. Each policy executes ten actions per query. Both GET variants add four tokens and task CE (weight 0.1). Full GET also predicts $4\times4$ future features (weight 0.05). Its training model has 331,111,304 parameters, of which 216,293,000 are trainable. The deployment checkpoint stores 243,993,864 parameters (243.99M).

\paragraph{Results.}
The baseline succeeds in 345 of 400 rollouts (86.25\%). Adding GET with task CE alone gives six more successes (351/400, 87.75\%), a gain of 1.50 percentage points. Adding future supervision gives three more (354/400, 88.50\%), a further 0.75 points. The full model gains 2.25 points overall, with the largest increase on Long (+10 points). Object improves by 6 points, Spatial stays at 92\%, and Goal drops by 7 points (Table~\ref{tab:smol_transfer}). GET thus improves overall success on a second policy in the SmolVLA family, although the gains vary by suite.

\section{LIBERO-Plus Subset Protocol}
\label{sec:plus_protocol}

\paragraph{Complete six-category results.}
We evaluated the 80K checkpoints once on 240 variants, with 2,040 rollouts per model. Tables~\ref{tab:plus_full} and~\ref{tab:plus_suites} group these same rollouts by perturbation and by task suite. GET-VLA outperforms XS-VLA under changes in background, language, and lighting. GET-VLA scores 27.00 percentage points below XS-VLA on camera shifts and 17.50 points below it on layout changes. The two policies perform similarly when the robot starts from a different state. Across all rollouts, XS-VLA achieves 57.35\% success and GET-VLA 56.81\%. Giving each category equal weight yields 60.38\% and 57.29\%, respectively. All differences use unrounded scores.

\begin{table}[ht]
\centering\scriptsize\setlength{\tabcolsep}{3pt}
\begin{tabular}{lrrr}
\toprule
Perturbation & XS: successes (\%) & GET: successes (\%) & $\Delta$ (pp)\\
\midrule
Background & 216/400 (54.00) & 242/400 (60.50) & +6.50\\
Camera & 210/400 (52.50) & 102/400 (25.50) & $-27.00$\\
Language & 256/400 (64.00) & 292/400 (73.00) & +9.00\\
Lighting & 247/400 (61.75) & 290/400 (72.50) & +10.75\\
Layout & 31/40 (77.50) & 24/40 (60.00) & $-17.50$\\
Robot init. & 210/400 (52.50) & 209/400 (52.25) & $-0.25$\\
\midrule
Pooled & 1170/2040 (57.35) & 1159/2040 (56.81) & $-0.54$\\
Macro (\%) & 60.38 & 57.29 & $-3.08$\\
\bottomrule
\end{tabular}
\caption{LIBERO-Plus success by perturbation. The macro average gives equal weight to the six evaluated categories. Sensor Noise is excluded.}
\label{tab:plus_full}
\end{table}

\begin{table}[ht]
\centering\scriptsize\setlength{\tabcolsep}{3pt}
\begin{tabular}{lrrr}
\toprule
Suite & XS: successes (\%) & GET: successes (\%) & $\Delta$ (pp)\\
\midrule
Spatial & 341/510 (66.86) & 333/510 (65.29) & $-1.57$\\
Object & 341/510 (66.86) & 340/510 (66.67) & $-0.20$\\
Goal & 242/510 (47.45) & 229/510 (44.90) & $-2.55$\\
Long & 246/510 (48.24) & 257/510 (50.39) & +2.16\\
\midrule
Total & 1170/2040 (57.35) & 1159/2040 (56.81) & $-0.54$\\
\bottomrule
\end{tabular}
\caption{Suite-level pooled success on the same six-category subset. Each suite contains 60 variants and 510 rollouts per model.}
\label{tab:plus_suites}
\end{table}

\paragraph{Post-hoc grouping.}
In the post-hoc analysis in Table~\ref{tab:plus}, we exclude camera shifts to examine the other five perturbations (200 variants, 1,640 rollouts per model). GET gains 5.91 percentage points when pooling rollouts and 1.70 points when weighting categories equally. Pooling gives less weight to layout changes, where GET performs worse, because this category has fewer rollouts. Table~\ref{tab:plus_full} includes camera shifts in both averages.

\paragraph{Selection.}
For each of the 40 original tasks, we selected one variant per category. We chose the official difficulty label closest to 2 and broke ties using a fixed SHA-256 ordering. Selection was independent of policy outcomes. Difficulty labels are specific to each category. After evaluation began, we excluded the entire Sensor Noise category because of its runtime. The remaining six categories comprise 240 variants across Background Textures, Camera Viewpoints, Language Instructions, Light Conditions, Objects Layout, and Robot Initial States.

\paragraph{Initial states and evaluation.}
Both models use the same variants and initial states. For a variant with $N$ official states, we use the first $\min(10,N)$, starting at index 0. Each of the 40 layout variants has one official state. We evaluate ten states for each of the other 200 variants, giving $200\times10+40=2{,}040$ rollouts per model. The base evaluation seed is 1000. We set the seed, reset the environment, load the official state, and run ten no-op steps before the policy takes control.

\newpage
\paragraph{Policy execution.}
We seed a separate generator for action noise using the suite, base task, episode, and decision index. At each query the policy uses ten flow-denoising steps and executes the first ten actions of its chunk. The action limits for Spatial, Object, Goal, and Long are 280, 280, 300, and 520 steps, respectively. For language perturbations we use the variant instruction from the official API. All other perturbations use the original LIBERO instruction. The policies receive matched noise at corresponding decisions, but their actions can lead to different trajectories. Numerical results can vary across hardware.

\paragraph{Aggregation.}
Let $s_{t,c}$ and $n_{t,c}$ be successes and valid rollouts for task $t$ in category $c$. We define
\begin{equation}
S_c=\frac{1}{40}\sum_{t=1}^{40}\frac{s_{t,c}}{n_{t,c}},\qquad
S_{\mathrm{macro}}=\frac{1}{6}\sum_{c=1}^{6}S_c.
\end{equation}
Pooling all successes and trials gives each rollout equal weight.
\begin{equation}
S_{\mathrm{weighted}}=\frac{\sum_{t,c}s_{t,c}}{\sum_{t,c}n_{t,c}}.
\end{equation}
Layout has 40 rollouts and each other category has 400. Its success rate is therefore less precise and contributes less to the pooled score. If a simulator or software error interrupts a rollout, we mark it as missing and rerun it after fixing the error. The totals include all required rollouts for every task and category.

The image-size fix for fog applies only to Sensor Noise, which is outside this six-category subset.

\begin{table}[h]
\centering\scriptsize\setlength{\tabcolsep}{3pt}
\begin{tabular}{lccc}
\toprule
Method & Checkpoint step & Task CE & Future\\
\midrule
XS-VLA & 80K & -- & --\\
GET-VLA & 80K & 0.1 & 0.05\\
\bottomrule
\end{tabular}
\caption{LIBERO-Plus subset configurations for the reported evaluation round. GET-VLA uses task CE and $4\times4$ future supervision.}
\label{tab:plus_checkpoints}
\end{table}

\normalsize
\clearpage

\onecolumn
\section{Additional Execution Comparisons}
\label{sec:additional_cases}
\begin{figure}[h]
\centering
{\setlength{\fboxsep}{10pt}\setlength{\fboxrule}{0.5pt}%
\fcolorbox{figureframe}{white}{\parbox[c]{\dimexpr\textwidth-2\fboxsep-2\fboxrule\relax}{\centering\includegraphics[width=0.94\textwidth]{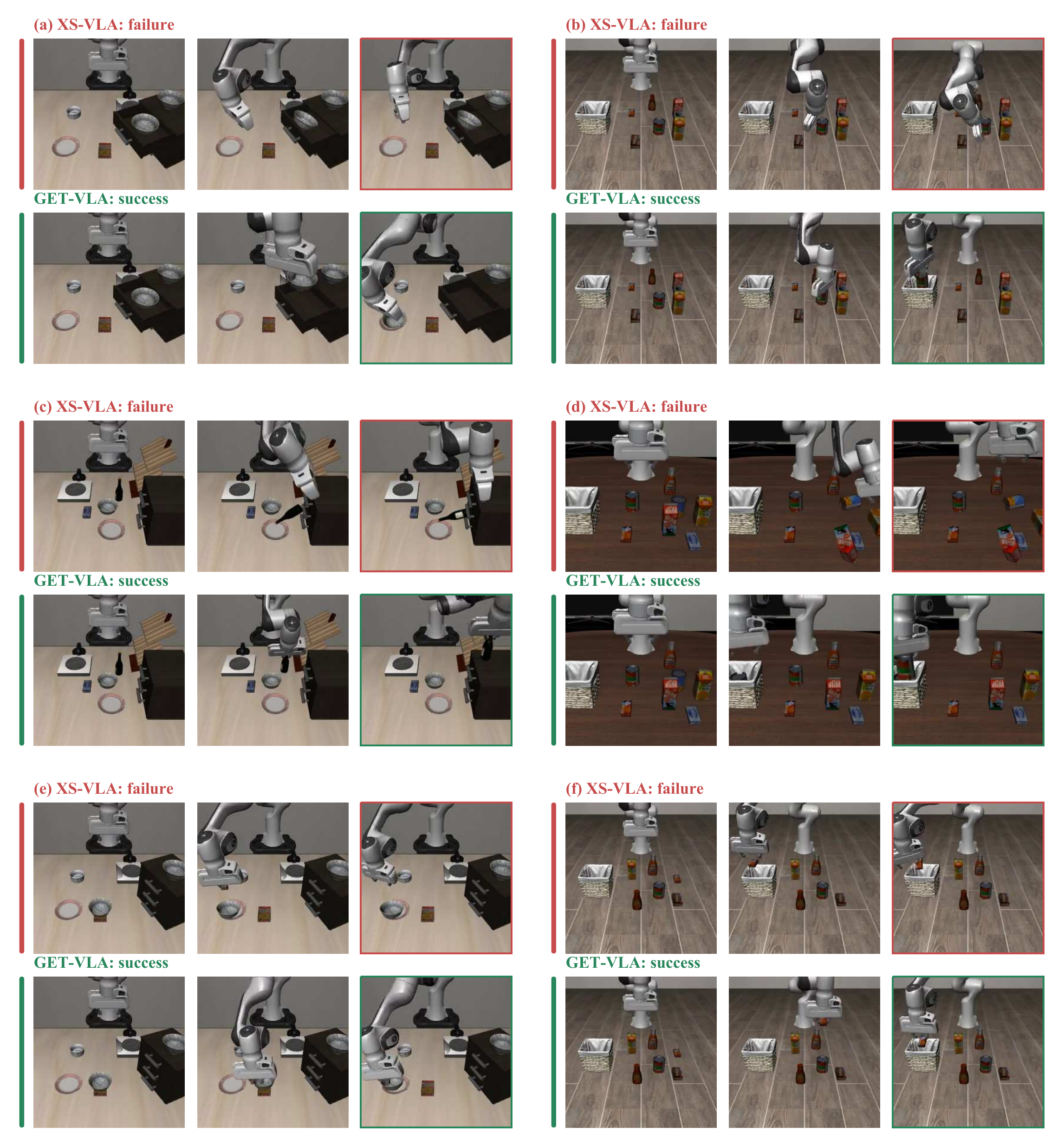}}}}
\caption{\textbf{Additional execution comparisons.} Red marks an XS-VLA failure and green a GET-VLA success. The columns show the start, the 60\% mark, and the end of each rollout.}
\label{fig:additional_cases_1}
\end{figure}

Figure~\ref{fig:additional_cases_1} shows six pairs of rollouts across the four LIBERO suites in which XS-VLA failed and GET-VLA succeeded. We selected pairs with visibly different outcomes and used different rollouts from those in Figure~\ref{fig:trajectories}. Within each pair, the policies received the same initial images, robot state, and instruction. Action-sampling noise could differ across the two rollouts.

\clearpage
\section{Real-Robot Evaluation on ALOHA}
\label{sec:real_robot}
\small

\paragraph{Tasks and data.}
We jointly trained one GET-VLA policy on three ALOHA tasks and evaluated its 100K checkpoint on each. The demonstrations, recorded at 30 FPS, totaled 1 hour 13 minutes 28 seconds. Cup placement accounted for 19 minutes 47 seconds, spoon-and-bowl placement for 21 minutes 52 seconds, and block stacking for 31 minutes 49 seconds. The three instructions in the recordings were ``Put the mug on the plate.'', ``Pick up the spoon and the bowl, place them on the plate.'', and ``Stack the cubes.''

\paragraph{Observations and model.}
The policy receives RGB images from the overhead camera and both wrist cameras, the task instruction, and the robot state. We pad and resize the $480\times640$ images to $512\times512$ and apply no additional image augmentation. The state and action vectors each have 14 dimensions. We preserve their recorded joint order and units and normalize each dimension by its training mean and standard deviation. A 16-layer SmolVLM2-256M backbone produces the four GET tokens. We mask the direct text input to the action branch, so the instruction reaches it through GET. We train the tokens with three-way task classification (weight 0.1) and regional feature prediction (weight 0.05). The predictor has a hidden width of 256. For each camera, it predicts a $4\times4$ grid of visual features ten frames (about 0.33 seconds) ahead. The action branch uses Huber loss ($\delta=1$). The base policy uses a 32-dimensional VAE latent. Its KL weight increases to 10 over the first 10K updates.

\paragraph{Training and deployment.}
The real-robot run starts from the same base-model weights used to initialize LIBERO training. The vision encoder and state projection are trainable, while some VLM parameters remain frozen. We use four RTX 3090 GPUs with training seed 1000 and an effective batch size of 32 (eight samples per GPU, processed in microbatches of four). AdamW uses $\beta=(0.9,0.95)$, $\epsilon=10^{-8}$, weight decay $10^{-10}$, and global gradient clipping at 10. The learning rate reaches $10^{-4}$ after 1K warm-up updates and decays to $2.5\times10^{-6}$ at 30K under a cosine schedule. At deployment, the policy predicts a 50-action chunk with ten flow-denoising steps and executes its first ten actions before querying the policy again.

\paragraph{Evaluation.}
We ran 20 trials per task. A cup trial counted as a success when the robot placed the cup on the plate. We stopped a trial and counted it as a failure if the cup tipped over or the robot moved abnormally. We gave the robot no assistance during cup trials.

\begin{table}[h]
\centering\small\setlength{\tabcolsep}{12pt}
\begin{tabular}{lrr}
\toprule
Task & Successful attempts & Success rate\\
\midrule
Cup on plate & 20/20 & 100\%\\
Spoon and bowl on plate & 18/20 & 90\%\\
Stack cubes & 4/20 & 20\%\\
\bottomrule
\end{tabular}
\caption{\textbf{GET-VLA on ALOHA.} We evaluate one 100K checkpoint over 20 trials per task. In a separate evaluation requiring stable cup placement, XS-VLA~\cite{xsvla} reports 18/20 for XS-VLA and 9/20 for its locally trained SmolVLA baseline.}
\label{tab:real_robot}
\end{table}

\begin{figure}[h]
\centering
\includegraphics[width=\textwidth,height=.81\textheight,keepaspectratio]{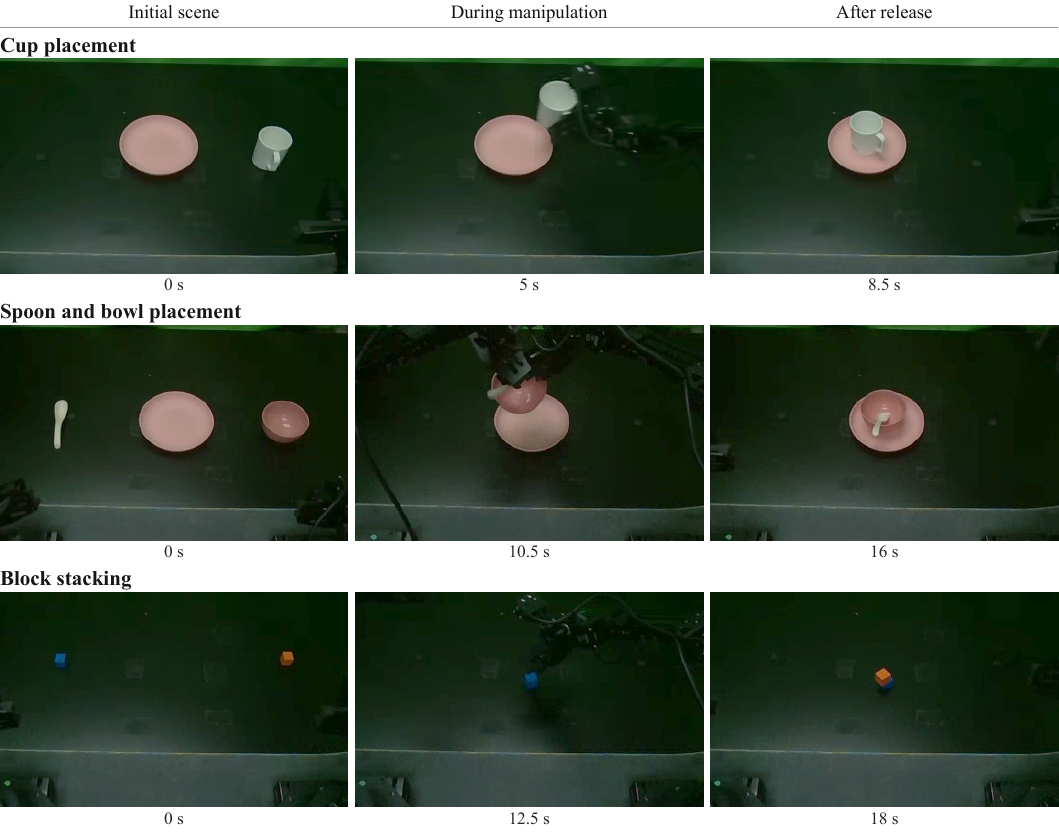}
\caption{\textbf{Three tasks performed by one GET-VLA policy.} Each row follows one successful attempt from the initial scene through manipulation to release. Times are relative to the first frame shown in each row. Table~\ref{tab:real_robot} reports success over all attempts.}
\label{fig:real_robot_sequences}
\end{figure}

\paragraph{Results.}
GET-VLA placed the cup on the plate in all 20 trials and placed both the spoon and the bowl on the plate in 18 of 20 (Table~\ref{tab:real_robot}). The same policy stacked the cubes in only 4 of 20 trials. In one failed stacking trial, the robot left the cubes unstacked. In one failed placement trial, it did not pick up the spoon. Figure~\ref{fig:real_robot_sequences} shows one successful execution of each task.

\clearpage
\normalsize
\subsection{Real-Robot Execution Sequences}
\end{document}